\documentclass[letterpaper]{article}
\usepackage{xcolor}
\usepackage{float}
\usepackage{hyperref}
\usepackage[arxiv]{arxiv_style}

\usepackage{graphicx}
\usepackage{booktabs}
\usepackage{tabularx}
\usepackage{array}
\usepackage{makecell}
\usepackage{amsmath,amssymb}
\usepackage{microtype}
\usepackage{listings}
\usepackage{xspace}
\usepackage{placeins}
\usepackage{float}

\definecolor{codegray}{gray}{0.38}
\definecolor{codekw}{rgb}{0.13,0.29,0.53}
\definecolor{codestr}{rgb}{0.15,0.45,0.20}
\lstdefinestyle{twinklepython}{
  language=Python,
  basicstyle=\ttfamily\scriptsize,
  keywordstyle=\color{codekw}\bfseries,
  commentstyle=\color{codegray}\itshape,
  stringstyle=\color{codestr},
  showstringspaces=false,
  breaklines=true,
  columns=fullflexible,
  frame=single,
  framesep=3pt,
  numbers=none,
  aboveskip=6pt,
  belowskip=6pt
}
\mlsystitlerunning{Twinkle: Composable Multi-Tenant TaaS Infrastructure}

\begin{document}

\twocolumn[
\mlsystitle{Twinkle: A Composable Training-as-a-Service Infrastructure for Multi-Tenant Post-Training}
\mlsyssetsymbol{equal}{*}

\begin{mlsysauthorlist}
\mlsysauthor{ModelScope Team, Alibaba Group Inc.}{equal}\\
\mlsysauthor{China Merchants Bank}{equal}
\end{mlsysauthorlist}
\mlsyskeywords{large language model post-training, distributed training, multi-tenancy, training as a service}
\vskip 0.3in
\begin{abstract}
Post-training workflows such as SFT, DPO, and GRPO differ in control flow as well as in loss, yet existing systems fix this control flow inside trainers, and each parameter-efficient task usually receives its own deployment of the base model. We present Twinkle, a Training-as-a-Service infrastructure for multi-tenant LLM post-training on NVIDIA GPUs and Huawei Ascend NPUs. Twinkle treats training \emph{operations} rather than training \emph{loops} as the unit of execution, so each algorithm is a client program over the same operations. It represents each tenant's adapter and training state as a logical resource over a shared, resident base model. Three tenants sharing a 284B-parameter model on 32 NPUs use 65.9\% less device memory, with a 4.9\% increase in update time, and a client-driven GRPO loop learns on par with veRL. Twinkle is the core training infrastructure at China Merchants Bank and backs a training service, where LoRA training of a 27B model costs the platform about US\$2.8 per million tokens, against the US\$4.10 that Tinker charges.
\par\vskip 0.06in
{\centering\small Repository: \url{https://github.com/modelscope/twinkle}\par}
\end{abstract}
]
{\let\thefootnote\relax\footnotetext{\hspace*{-\footnotesep}\textsuperscript{*}Equal contribution.}}

\section{Introduction}
\label{sec:introduction}
Large language model (LLM) post-training now spans workflows that differ in control flow as well as in objective. Supervised fine-tuning (SFT) updates a model on labeled sequences and direct preference optimization (DPO) compares preferred and rejected responses~\citep{rafailov2023dpo}; Group Relative Policy Optimization (GRPO) alternates generation, reward evaluation, and policy updates~\citep{shao2024deepseekmath}, and Generalized Knowledge Distillation (GKD) adds a teacher that evaluates sequences generated by a student~\citep{agarwal2024gkd}. These workflows differ in when data becomes available, which models participate in an iteration, and how long training and sampling states persist.

One source of friction is the boundary between an algorithm and its execution framework. Trainer-based libraries package established recipes, but changing the outer loop crosses their internal boundaries. Extending a supervised trainer with on-policy GKD, for example, requires the student to generate sequences, the teacher to score those sequences, and the feedback to enter the student's loss before the update; when a trainer owns these stages, each one means changing its generation and update paths.

A second difficulty is the cost of keeping a large base model resident. LoRA trains a small set of adapter parameters while freezing the base weights~\citep{hu2022lora}, yet an independently deployed job still carries the whole base model. In our evaluated configuration, the 284B-parameter DeepSeek-V4-Flash-0731 runs across 32 Huawei Ascend NPUs; a separate deployment per adapter task duplicates this base even though each task updates only its own adapter. Sharing the base requires keeping each tenant's gradients, optimizer, learning-rate schedule, and progress apart within distributed layouts fixed when the model is wrapped: FSDP shards the parameters present at wrapping, and Megatron allocates gradient buffers over the registered parameters.

These difficulties meet in a shared training service. Independently written client programs issue operations as their data become ready, and each expects its training state to persist between calls.

Existing systems address parts of these requirements (Section~\ref{sec:related-work}). HybridFlow organizes distributed RL computation and data dependencies~\citep{sheng2024hybridflow}; Tinker and SkyRL expose training operations to client programs~\citep{tinker2025,skyrl2025}; and mLoRA addresses shared-adapter training~\citep{ye2023mlora}.

We present Twinkle, a Training-as-a-Service infrastructure built on two design choices. Training operations, rather than entire training loops, form the execution boundary: clients determine operation order and algorithm-specific data transformations, and workers perform tensor computation. Tenant state is a logical resource separate from a physical model deployment: adapters and their training contexts share a resident frozen base. Together, these choices let SFT, DPO, GRPO, and GKD reuse the same operations while keeping their own control flow and state.

Three components implement these choices. The Program Interface defines the operations and logical handles through which clients compose training workflows. The Execution Runtime dispatches each operation onto configured worker groups and parallel meshes, locally, on Ray, or behind an HTTP gateway. The Tenant State Manager maps each tenant to a preallocated LoRA slot and its training context without rebuilding the distributed parameter layout.

Developed jointly by China Merchants Bank and Alibaba ModelScope and open-sourced at \url{https://github.com/modelscope/twinkle}, Twinkle runs on Transformers and Megatron-LM over NVIDIA CUDA and Huawei Ascend, for dense and MoE models from 1.5B to 284B parameters (Section~\ref{sec:eval-coverage}). Sharing the base moves a tenant's loss no further than rerunning its solo job (Section~\ref{sec:eval-isolation}). Three DeepSeek-V4-Flash-0731 tenants run on 32 NPUs instead of 96, with 65.9\% less aggregate device memory and a 4.9\% increase in amortized update time (Section~\ref{sec:eval-resource-sharing}). Client-driven GRPO learns on par with veRL and takes 12.5\% and 33.3\% less time per step on GPU and NPU (Sections~\ref{sec:eval-grpo-rewards} and~\ref{sec:eval-performance}). In production, Twinkle is the core training infrastructure at China Merchants Bank and backs an external service whose training cost is below Tinker's price (Section~\ref{sec:eval-deployment}). The same operations also drive self-evolving training, which improves all ten reported benchmark scores of Qwen3-4B (Section~\ref{sec:exploration}).

Our contributions are threefold:
\begin{enumerate}
    \item We develop an operation-oriented programming model that separates client-owned training control flow from topology-aware execution, so multiple post-training workflows share one computation interface.
    \item We design tenant state virtualization through preallocated LoRA slots, runtime rank slicing, and per-tenant training contexts, separating logical adaptation tasks from resident distributed base models.
    \item We implement the design across two training backends and GPU/NPU platforms and evaluate it on shared-model resource cost, tenant isolation, and end-to-end training workflows.
\end{enumerate}
\section{Related Work}
\label{sec:related-work}
\paragraph{Operation-oriented training services.}
Tinker exposes forward--backward computation, optimizer updates, and sampling as operations that client programs compose into training workflows~\citep{tinker2025}; SkyRL and TuFT serve this API over their own backends~\citep{skyrl2025,tuft2025}. In this API each request carries its training data inline, and none of the three systems runs on Ascend NPUs. OpenTinker instead runs a complete PPO iteration on the server and assigns dedicated GPUs to each job~\citep{opentinker2026}, so the server owns the training loop and jobs share no model. Twinkle keeps Tinker's operation granularity and runs Tinker programs (Section~\ref{sec:compatibility-layer}), but the same program also runs locally or on Ray without a server, large intermediate data moves between components by reference rather than through the client (Section~\ref{sec:data-transfer}), and the same operations run on NVIDIA GPUs and Ascend NPUs. Appendix Table~\ref{tab:comparison} compares these systems.

\paragraph{RL and fine-tuning frameworks.}
HybridFlow, the system underlying veRL, combines centralized workflow control with distributed computation~\citep{sheng2024hybridflow}, and AReaL decouples generation from training and manages the resulting policy staleness~\citep{fu2025areal}. Fine-tuning frameworks such as LlamaFactory and SWIFT provide integrated, configurable training recipes~\citep{llamafactory,msswift}. In these frameworks, changing the dependencies among generation, scoring, and optimization can require modifying the trainer; Twinkle leaves this ordering to the client program.

\paragraph{Shared-adapter training.}
Punica and S-LoRA share one base model across adapters for inference~\citep{chen2023punica,sheng2023slora}; training must additionally keep each adapter's gradients, optimizer state, and progress apart under the backend's parameter sharding. mLoRA and LobRA train multiple adapters over a shared base~\citep{ye2023mlora,lin2025lobra}. TuFT preallocates adapter pools of fixed ranks on a data-parallel FSDP2 model~\citep{tuft2025}. SkyRL trains multiple adapters on its Megatron backend only, keeping one adapter on the device, swapping the others with host memory, and requiring all adapters to share one rank; its FSDP backend trains one adapter per worker group~\citep{skyrl2025}. Twinkle preallocates slots at a maximum rank, so tenants with different ranks stay resident together, binds each tenant to a slot and its own training context, and does so on both FSDP2 and Megatron without changing the resident model's layout (Section~\ref{sec:tenant-state-manager}).

\section{System Architecture}
\label{sec:system-architecture}
\begin{figure}[t]
\centering
\includegraphics[width=\columnwidth]{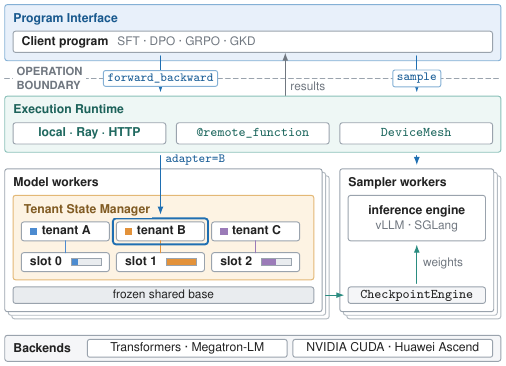}
\caption{\textbf{Architectural overview of Twinkle.} The client program issues operations; the Execution Runtime dispatches each to worker groups (stacked cards: multiple ranks with one layout). In the model workers, the operation's adapter selects that tenant's context and LoRA slot over the frozen shared base.}
\label{fig:architecture}
\end{figure}

Twinkle runs independently written training programs over shared, resident base models. Three components divide the work (Figure~\ref{fig:architecture}):

\begin{itemize}
\item The \textbf{Program Interface} (Section~\ref{sec:program-interface}) exposes stateful operations at mini-batch granularity. A client program decides which operations run and in what order, so each algorithm is a program over them (Section~\ref{sec:operation-centric-training}).
\item The \textbf{Execution Runtime} (Section~\ref{sec:execution-runtime}) maps each call onto worker groups through a logical DeviceMesh. The same component code runs locally, on Ray~\cite{moritz2018ray}, and over HTTP; data moves between components by reference, bypassing the client program.
\item The \textbf{Tenant State Manager} (Section~\ref{sec:tenant-state-manager}) binds each tenant to a preallocated LoRA slot for its adapter weights and a training context for its optimizer, scheduler, and loss, without rebuilding the resident base model or changing its distributed parameter layout.
\end{itemize}

In a training step, a client issues \texttt{forward\_backward} for adapter B (Figure~\ref{fig:architecture}); the Execution Runtime dispatches it across the model workers, and the Tenant State Manager activates B's slot and context.

\section{Program Interface}
\label{sec:program-interface}
\begin{figure}[t]
\centering
\includegraphics[width=\columnwidth]{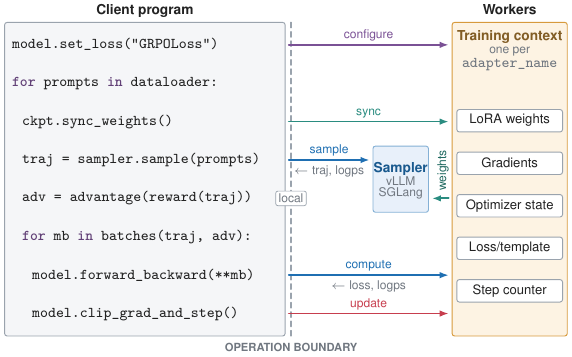}
\caption{\textbf{Program Interface.} A simplified GRPO client program (left) calls worker operations (right). Training state persists in the per-adapter context; only compact results return, and weights leave it only through explicit operations (\texttt{sync\_weights}, \texttt{save}).}
\label{fig:program-interface}
\end{figure}

Twinkle splits a training job at the operation boundary (Figure~\ref{fig:program-interface}). The client program owns control flow: which operations run, in what order, and how data moves between them, for example from sampled trajectories to rewards and advantages. The workers own tensor computation and training state. Training state lives in a training context, one per adapter (named by \texttt{adapter\_name}), which persists across calls; only compact results such as losses, log-probabilities, and trajectories return to the client. The same program runs locally or on Ray by changing the runtime mode, and over HTTP through a client that exposes the same operations.

\subsection{Operation Interface}
\label{sec:operation-interface}
The model exposes four categories of operations, all scoped to a training context (Appendix~\ref{sec:primitive-operations}). Configuration operations bind a loss, optimizer, learning-rate scheduler, template, and input processor; most have defaults (cross-entropy loss, the model's chat template), but an optimizer must be set before the first update. Computation operations (\texttt{forward\_only}, \texttt{forward\_backward}) evaluate a mini-batch and accumulate gradients. They return the loss and per-token log-probabilities; logits, $V$ times larger, return only on request. Update operations (\texttt{clip\_grad\_and\_step}) clip gradients, step the optimizer and scheduler, and clear gradients. Persistence and observation operations save and load checkpoints and report metrics. Sampling and weight synchronization go through the sampler and checkpoint engine (Section~\ref{sec:supporting-components}).

Operations depend on state left by earlier calls. An update takes effect only at a gradient-accumulation boundary, tracked by the context's step counter. Sampling sees new weights only after an explicit \texttt{sync\_weights} or a sampler-ready \texttt{save}. As in a local PyTorch loop, the program, not the server, owns this ordering.

The interface works at mini-batch granularity. A finer interface, such as per-layer calls, would ship activations across the boundary and break Megatron's pipeline schedule (Section~\ref{sec:operations-to-backends}). A coarser one, such as a per-algorithm \texttt{train\_step}, would move the loop back to the server, so every new algorithm would again need server changes.

\subsection{Composing a Training Loop}
\label{sec:composing-a-training-loop}
Figure~\ref{fig:program-interface} shows a GRPO loop written against this interface. Line~1 configures the loss once. Each iteration pushes the current LoRA weights to the vLLM sampler (line~3) and samples trajectories with their log-probabilities (line~4). The client computes rewards and group-relative advantages locally (line~5); this is where RL algorithms usually differ, and changing it needs no server change (Section~\ref{sec:changing-the-baseline}). Lines~6--8 loop over mini-batches, each a \texttt{forward\_backward} on the old log-probabilities and advantages, followed by an update. The client thus decides when weights move, how trajectories become training signals, and how many updates each rollout feeds.

\subsection{Supporting Components}
\label{sec:supporting-components}
The stages around the model are components with narrow interfaces over shared types such as \texttt{Trajectory}. A program picks and orders them, and swapping an implementation leaves the training code unchanged (Appendix~\ref{sec:components-and-rl-pipeline-implementations}).

For RL, a \texttt{Sampler} (Section~\ref{sec:sampling-backends}) produces trajectories with generation log-probabilities, \texttt{Reward} scores them, and \texttt{Advantage} applies a selectable estimator: group-relative, GAE, or leave-one-out. Sampling is defined by its protocol, not its engine: the same sampler can be served as an OpenAI-compatible endpoint to an agent that runs its own loop, and an external OpenAI-compatible service can stand in as a \texttt{Sampler}.

For agentic RL, a multi-turn rollout interleaves generation with tool calls. Tools run in an \texttt{Env} with uniform \texttt{reset} and \texttt{step} operations, so a task can choose Firecracker microVMs for untrusted code or a local subprocess for cheap verifier checks without changing the training program.

\subsection{Handles and Sessions}
\label{sec:handles-and-sessions}
\label{sec:compatibility-layer}
Over HTTP, a client names logical resources and never sees workers or devices. A model handle names a deployed base model by \texttt{model\_id} and a training context by \texttt{adapter\_name}; adding an adapter creates a context without redeploying the base weights, and the Tenant State Manager decides where it lives (Section~\ref{sec:tenant-state-manager}). Every request carries a session id, and a heartbeat keeps the session alive. When a client disconnects or crashes, the server reclaims its contexts after the session expires, so an abandoned job does not hold adapter slots indefinitely. Calls that change gradients or weights carry a per-adapter sequence number, and a retried call returns the original result instead of applying the update twice. The HTTP service is compatible with the Tinker API~\cite{tinker2025}: its operations have the same granularity, so a Tinker program runs on Twinkle with the official SDK pointed at a Twinkle endpoint, and each request maps onto native operations (Appendix~\ref{sec:appendix-native-and-tinker-compatible-api-mappin}).

\section{Execution Runtime}
\label{sec:execution-runtime}
\begin{figure}[t]
\centering
\includegraphics[width=\columnwidth]{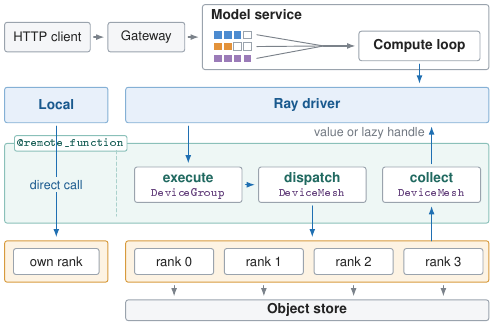}
\caption{\textbf{Execution Runtime.} \texttt{@remote\_function} wraps every component method and is the only place execution modes differ. Locally, each process runs the method on its own rank. On Ray, the driver picks workers from the DeviceGroup, splits inputs and selects result ranks by the DeviceMesh, and returns a value or a lazy handle that consumers resolve from the object store. Over HTTP, the model service is a Ray driver whose per-key FIFO queues are served round-robin by one compute loop per replica.}
\label{fig:execution-runtime}
\end{figure}

The Execution Runtime turns an operation call (Section~\ref{sec:program-interface}) into work on physical workers. It binds each component instance to a group of workers, splits the call's inputs across them according to the parallel layout, and collects their results for the caller (Figure~\ref{fig:execution-runtime}). The same component code runs on three targets: local processes, a Ray cluster, and an HTTP service built on Ray. Placement and parallel layout come from configuration, not code.

\subsection{Execution Targets and Topology}
\label{sec:execution-targets-and-topology}
\texttt{twinkle.initialize} selects a runtime mode. In \emph{local} mode, components run in the current processes, from one device to a multi-process \texttt{torchrun} job, which suits debugging. In \emph{ray} mode, each component becomes a group of Ray actors across the cluster. The HTTP service runs on top of ray mode as a set of Ray Serve applications.

Two configuration objects place a component. A \texttt{DeviceGroup} is a resource pool: ranks, a device type (GPU, NPU, or CPU), and devices per worker. A \texttt{DeviceMesh} is the parallel layout over those ranks, with data, fully sharded, tensor, pipeline, context, and expert dimensions. Re-parallelizing edits the mesh, not the code.

\subsection{Declarative Dispatch and Collection}
\label{sec:declarative-dispatch-and-collection}
Placement and data movement are declared on the component, not written at call sites. \texttt{@remote\_class} sets which workers in the group hold an instance: a dataset or \texttt{DataLoader} runs on one worker, a model on all of them. \texttt{@remote\_function} wraps each method in three phases (Figure~\ref{fig:execution-runtime}). \texttt{execute} picks the workers that run the call: all, the first, or the caller's peer. \texttt{dispatch} splits the inputs: broadcast, even slices, or slices by data rank from the DeviceMesh. \texttt{collect} merges the per-worker returns: as a list, flattened, averaged or summed, taken from one rank, or by a custom function. Table~\ref{tab:component_policies} lists the policies.

The declarations encode what each method needs. \texttt{forward\_backward} uses \texttt{slice\_dp}: ranks that share a data coordinate receive the same slice, and the backend partitions tensors among these tensor- and pipeline-parallel peers. Its collector keeps one return per data rank, from the last pipeline stage, where the loss is computed. The sampler's \texttt{sample} also uses \texttt{slice\_dp} but flattens the returned trajectories into one list. Because slices come from the mesh at call time, moving the model from $\text{DP}{=}2,\text{TP}{=}2,\text{PP}{=}2$ to $\text{DP}{=}4,\text{TP}{=}2$ changes how its batch is split without changing the call.

\subsection{Data Transfer}
\label{sec:data-transfer}
The client program decides where data goes, but the data does not have to pass through it. On Ray, a call can return a lazy handle instead of a value. A batch from the \texttt{DataLoader}, for example, reaches the model as a handle: the driver forwards it unchanged to every model worker, and each worker fetches the batch from the Ray object store, applies the DataLoader's collector, and takes its own slice under the model's dispatch policy and mesh. Over HTTP, a \texttt{DataRef} plays the same role. It is a small token pointing to rows that the data-plane service keeps in a TransferQueue. The sampler writes trajectories there, and the model reads them in \texttt{forward\_backward\_from\_data\_plane}; the client passes only the reference.

\subsection{Service Scheduling}
\label{sec:service-scheduling}
A model-service replica serves many tenants on one resident model, so it orders their operations before they reach the workers. Each request enters a queue keyed by adapter, or by user token when no adapter is named. One compute loop per replica serves these queues, FIFO within a key and round-robin across keys. Operations of one adapter therefore run in the order the client issued them, and a tenant cannot crowd out others by submitting more. Scheduling is non-preemptive: a long operation, such as saving a large checkpoint, delays every other key on the replica, and a timeout ends the client's wait without interrupting the operation.

\section{Tenant State Manager}
\label{sec:tenant-state-manager}
\begin{figure}[t]
\centering
\includegraphics[width=\columnwidth]{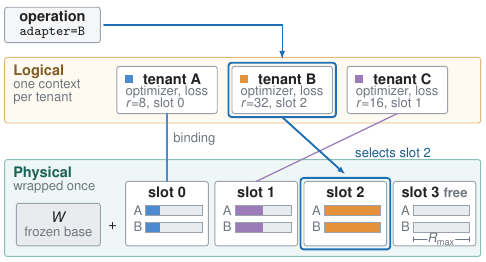}
\caption{\textbf{Tenant State Manager.} Physical: $K$ LoRA slots of rank $R_{\max}$ on every target module; the colored part of each slot is its tenant's rank $r$. Logical: one training context per tenant (optimizer, scheduler, loss, template, step count), bound to a slot. An operation for tenant B selects B's context and slot~2.}
\label{fig:tenant-state-manager}
\end{figure}

In LoRA-based post-training \cite{hu2022lora}, tenants differ only in a small set of adapter weights and in how they train them, yet a dedicated deployment gives each tenant its own copy of the base model. The Tenant State Manager lets tenants share one resident base instead. It separates what belongs to a tenant from what belongs to the model: the model owns a fixed set of adapter slots, and each tenant owns a training context bound to one of them (Figure~\ref{fig:tenant-state-manager}). Tenants then arrive and leave by changing bindings, while the wrapped model stays unchanged. The design is not limited to LoRA: the same slots also hold full-weight copies for hybrid training, and a deployment can instead give one tenant all parameters (Section~\ref{sec:beyond-lora}).

\subsection{Preallocated Slots and Tenant Binding}
\label{sec:preallocated-slots-and-tenant-binding}
Distributed backends fix the parameter set when they wrap the model. FSDP \cite{zhao2023fsdp} shards the parameters present at wrapping, and Megatron-LM \cite{shoeybi2019megatron} allocates contiguous gradient buffers over them. Adding an adapter afterwards would mean rewrapping a model that other tenants are training. Twinkle therefore adds $K$ adapter slots of rank $R_{\max}$ to every target module before wrapping ($K{=}5$ and $R_{\max}{=}32$ by default). All slots share one shape, and their tensors are never reallocated.

Admitting a tenant binds it to a free slot; admission fails if no slot is free or the tenant's rank $r$ exceeds $R_{\max}$. The binding records the tenant's own adapter configuration, so tenants of different ranks share slots of one shape through rank slicing: a forward pass uses only the first $r$ rows of the slot's $A$ and the first $r$ columns of its $B$, scaled by the tenant's $\alpha/r$ (Appendix~\ref{sec:appendix-dual-computational-pathways-for-multi-t}). The remaining rows take no part in the computation and receive no gradient. The backend thus sees one fixed set of parameter names and shapes, whichever tenants are bound.

The cost is reserved memory: adapter storage grows with $K \times R_{\max}$ whether or not slots are bound, and a rank-8 tenant still occupies a full slot. In exchange, admission and release never touch the distributed layout. In the HTTP service, each replica holds its own slots; the router sends a tenant's requests to the replica that holds its slot and places new tenants on replicas with free slots.

\subsection{Training Contexts and Isolation}
\label{sec:per-tenant-training-contexts}
\label{sec:context-activation-and-isolation}
A slot holds a tenant's weights but not how the tenant trains them. That lives in a training context, created when the tenant is admitted and kept by every model worker in a table keyed by tenant name. A context has three parts. \emph{Update state} is the tenant's optimizer, learning-rate scheduler, gradient-accumulation setting, and step counter. \emph{Task configuration} is its loss, chat template, and input processor. \emph{Runtime records} hold the inputs and outputs of its latest forward pass, its loss, token count, and metrics, kept separately for training and evaluation. Because these records are per tenant, split operations (Section~\ref{sec:operation-interface}) keep their intermediate results apart even when several tenants share a worker.

Since everything that distinguishes one training job from another lives in the context, tenants on one base need not run the same kind of job. One tenant can run rank-8 supervised fine-tuning, a second rank-32 continued pretraining, a third GRPO, and a fourth only score sequences with forward passes, all without a task-specific trainer on the server.

Every stateful operation names its tenant. On each model worker, the name resolves through the binding to a slot and a context. The worker makes that slot the active adapter, which switches a pointer and copies no weights, and runs the operation with the context's loss, template, and processor. Exactly one slot is active per operation, so tenants share the base by taking turns rather than by mixing their samples in one batch.

Updates stay within the tenant because each optimizer covers only its own slot. The Transformers backend builds the optimizer's parameter groups from that slot, and the Megatron backend hides all other parameters while the optimizer is constructed. Gradients are scoped the same way: inactive slots take no part in the forward pass and receive no gradient, and a tenant's \texttt{zero\_grad} clears only its slot.

Each operation runs alone on its replica (Section~\ref{sec:service-scheduling}), so no two operations touch the model at once. Atomicity covers single operations, not sequences: another tenant's operations may run between a tenant's \texttt{forward\_backward} and its \texttt{step}. Because no gradient or record is shared, this interleaving leaves the tenant's state unchanged, and a tenant can accumulate gradients over several calls while others train.

\subsection{Checkpoints and Reclamation}
\label{sec:checkpoints-and-reclamation}
A checkpoint stores a tenant's adapter, not its slot. Saving takes only the first $r$ ranks of each $A$ and $B$ and strips the slot name from parameter keys. Loading writes it into whichever slot the tenant is bound to at that moment, which can be a different slot or, with shared storage, another replica.

A slot is released when its tenant is removed, when the tenant's session misses heartbeats for a timeout, or when the adapter reaches a maximum lifetime. All three take the same cleanup path. On expiry, the tenant's queued operations are failed first; then its context is dropped, its binding removed, and its slot reset to the initial weights, after which the router counts the slot as free. The slot's tensors stay in device memory for the next tenant.

\subsection{Beyond LoRA}
\label{sec:beyond-lora}
The mechanisms above are described for LoRA, but Twinkle also trains all parameters, or a hybrid of full and LoRA updates. A deployment is configured for one of three training modes: LoRA, hybrid, or full; in every mode the client issues the same operations.

\textbf{Full-parameter training.} In full mode, the client creates its model without a LoRA configuration and issues the same operations as a LoRA tenant, on both the Transformers and Megatron backends. Because the tenant updates the resident weights themselves, a full-mode deployment serves one tenant at a time; when it leaves, the server reloads the base weights for the next.

\textbf{Hybrid training.} Hybrid training updates a few modules in full and the rest with LoRA. Offline, Twinkle selects, up to a parameter budget, the attention and MLP projections whose singular-value spectra decay most slowly, which low-rank updates fit worst. Each selected module holds the frozen base weight and $K$ full copies, preallocated with the adapter slots before wrapping (Section~\ref{sec:preallocated-slots-and-tenant-binding}); a hybrid tenant bound to slot $k$ computes these modules with copy $k$, and a LoRA tenant uses the base weight. The tenant's optimizer and reclamation (Section~\ref{sec:checkpoints-and-reclamation}) cover copy $k$ along with the slot, so hybrid and LoRA tenants share one resident base in one deployment. Hybrid training runs on Transformers.

Table~\ref{tab:hybrid} compares hybrid training with LoRA and full fine-tuning. On Llama-2-7B~\cite{touvron2023llama2}, it matches full fine-tuning on MATH-500~\cite{math500} with 34.8\% less training memory and exceeds it on HumanEval~\cite{humaneval} with 20.3\% less. On Qwen3.5-9B~\cite{qwen35_9b2026}, it scores higher than both on FinQA~\cite{chen2021finqa} and TAT-QA~\cite{zhu2021tatqa}, and on MMLU~\cite{hendrycks2021mmlu} it forgets less than full fine-tuning but more than LoRA.

\begin{table}[t]
\centering
\caption{Hybrid training against LoRA and full fine-tuning (Full). Hybrid trains 30\% of the candidate parameters in full with LoRA rank 64; global batch 64. All runs use Ascend NPUs, four for Llama-2-7B. Untuned Qwen3.5-9B scores 0.866 on MMLU.}
\label{tab:hybrid}
\vskip 0.1in
\scriptsize
\begin{tabular*}{\columnwidth}{@{\extracolsep{\fill}}l l r r r@{}}
\toprule
Model & Metric & LoRA & Full & Hybrid \\
\midrule
Llama-2-7B & MATH-500 acc. & 0.128 & 0.208 & 0.206 \\
 & \quad memory (GiB) & 33.0 & 63.8 & 41.6 \\
 & HumanEval pass@1 & 0.183 & 0.268 & 0.317 \\
 & \quad memory (GiB) & 43.6 & 63.9 & 50.9 \\
\midrule
Qwen3.5-9B & FinQA acc. & 0.456 & 0.458 & 0.715 \\
 & TAT-QA acc. & 0.572 & 0.589 & 0.780 \\
 & TAT-QA F1 & 0.674 & 0.694 & 0.861 \\
 & MMLU acc. & 0.850 & 0.795 & 0.836 \\
\bottomrule
\end{tabular*}
\end{table}

\section{Backend and Hardware Integration}
\label{sec:backend-engines-and-hardware-platform-integratio}
The operation interface fixes what an operation means; each backend decides how to execute it. One training loop, including its loss, therefore runs on two training backends, three sampling engines, and GPUs or NPUs.

\subsection{Training Backends}
\label{sec:operations-to-backends}
On Transformers~\cite{wolf2020transformers}, \texttt{forward}, \texttt{calculate\_loss}, and \texttt{backward} are separate operations. Megatron~\cite{shoeybi2019megatron,narayanan2021megatron} interleaves the forward and backward passes of micro-batches within one pipeline schedule, so its backend runs \texttt{forward\_backward} as one scheduler call, with the DeviceMesh mapped onto Megatron's parallel sizes. On both, the loss stays with the client: Megatron runs it as a per-micro-batch callback on the last pipeline stage, and both pass it the same \texttt{ModelOutput} contract (Appendix~\ref{sec:loss-contract-and-shipped-objectives}).

\subsection{Sampling Backends}
\label{sec:sampling-backends}
Samplers on vLLM~\cite{kwon2023vllm}, SGLang~\cite{zheng2024sglang}, and Transformers share one \texttt{Sampler} interface, so changing the engine leaves the training program unchanged. vLLM and SGLang receive trained weights from the checkpoint engine over NCCL or HCCL; vLLM also accepts LoRA-only updates. The Transformers sampler can generate on the training workers' own weights, so evaluation and offline sampling need neither a second model copy nor a weight sync.

\subsection{Hardware Integration}
\label{sec:hardware-integration-and-kernel-specialization}
A Platform layer resolves the device, communication backend (NCCL or HCCL), and RNG state at initialization, so the training loop names neither. Megatron runs on Ascend through MindSpeed~\cite{mindspeed2024repo}, and a kernel registry substitutes Ascend operators or Liger kernels~\cite{hsu2024liger} where available (Appendix~\ref{sec:appendix-kernel-operator-catalog}). Table~\ref{tab:coverage} lists the configurations evaluated.
\section{Examples: Writing and Modifying Algorithms}
\label{sec:operation-centric-training}

Because the operation boundary sits at mini-batch granularity (Section~\ref{sec:operation-interface}), an algorithm is a program over the same operations. Algorithms differ in which operations the program calls, in what order, what data flows between them, and which loss it binds; the computation and update operations, and the workers behind them, are shared by all algorithms.
\subsection{Algorithms as Programs}
\label{sec:algorithms-as-programs}
Table~\ref{tab:operation-composition} lists the program each of five algorithms runs per iteration in Twinkle's repository. All five call the same computation and update operations; they differ in the program around them. DPO obtains its reference by calling \texttt{forward\_only} on the policy itself with the adapter disabled, so no reference model is deployed. PPO makes the same call for its KL penalty, which it folds into the rewards, and adds a critic: a second model with a value head, whose \texttt{forward\_only} supplies values for GAE and which is updated after the policy in every mini-batch. On-policy GKD uses a second sampler as the teacher: it generates no tokens and returns top-k log-probabilities over the student's completions, which the student consumes in \texttt{forward\_backward}. The remaining differences are components: the loss bound to each model and, for RL, the advantage estimator the program calls. None of the five adds an operation or moves its loop onto the workers.

\begin{table}[t]
  \centering
  \caption{\raggedright \textbf{Per-iteration programs.} \textsf{fo}: \texttt{forward\_only}; \textsf{fb}: \texttt{forward\_backward}; \textsf{step}: \texttt{clip\_grad\_and\_step}; $[\cdot]^{k}$: per mini-batch (PPO: several epochs).}
  \label{tab:operation-composition}
  \vskip 0.1in
  \footnotesize
  \setlength{\tabcolsep}{3pt}
  \renewcommand{\arraystretch}{1.1}
  \begin{tabular}{@{}l>{\raggedright\arraybackslash}p{0.52\columnwidth}>{\raggedright\arraybackslash}p{0.27\columnwidth}@{}}
    \toprule
    & Program & Components \\
    \midrule
    SFT & \textsf{fb} $\to$ \textsf{step} & CE loss \\
    DPO & \textsf{fo} (adapter off) $\to$ \textsf{fb} $\to$ \textsf{step} & DPO loss \\
    GRPO & sync $\to$ sample $\to$ reward $\to$ advantage $\to$ $[$\textsf{fb} $\to$ \textsf{step}$]^{k}$ & GRPO loss, group advantage \\
    PPO & sync $\to$ sample $\to$ reward $\to$ policy \textsf{fo} (adapter off), critic \textsf{fo} $\to$ GAE $\to$ $[$policy \textsf{fb} $\to$ \textsf{step}; critic \textsf{fb} $\to$ \textsf{step}$]^{k}$ & PPO and value losses, GAE, value model \\
    GKD & sync $\to$ student sample $\to$ teacher scoring $\to$ \textsf{fb} $\to$ \textsf{step} & GKD loss, teacher sampler \\
    \bottomrule
  \end{tabular}
\end{table}

\subsection{Changing the Advantage Baseline}
\label{sec:changing-the-baseline}
RLOO~\cite{ahmadian2024back} baselines each completion with the mean reward of the other completions for the same prompt. In Twinkle the baseline belongs to the advantage component called on line~5 of Figure~\ref{fig:program-interface}, so switching GRPO to RLOO replaces \texttt{GRPOAdvantage} with \texttt{RLOOAdvantage}, which takes the same arguments; sampling, the loss, and the update calls stay as they are.

TRL~\cite{vonwerra2022trl} computes GRPO's group-mean baseline inside the \texttt{\_generate\_and\_score\_completions} method of \texttt{GRPOTrainer}, the method that also runs generation and reward scoring, and exposes no option to replace it. Changing the baseline therefore means overriding that method, and TRL itself ships RLOO as a separate \texttt{RLOOTrainer} with its own version of it. In Twinkle the point where algorithms differ is a line of the program; in a Trainer it sits inside a method that also owns generation and scoring.

\FloatBarrier
\section{Evaluation}
\label{sec:evaluation}
We evaluate whether Twinkle trains correctly (Sections~\ref{sec:eval-isolation}--\ref{sec:eval-grpo-rewards}), what it costs (Sections~\ref{sec:eval-resource-sharing}--\ref{sec:eval-remote-overhead}), and how broadly it applies (Sections~\ref{sec:eval-coverage}--\ref{sec:eval-deployment}). Experiments run on Huawei Ascend NPUs and NVIDIA B200 GPUs; Appendix~\ref{sec:appendix-experimental-environments} lists software versions.
\begin{figure*}[t]
\centering
\includegraphics[width=\textwidth]{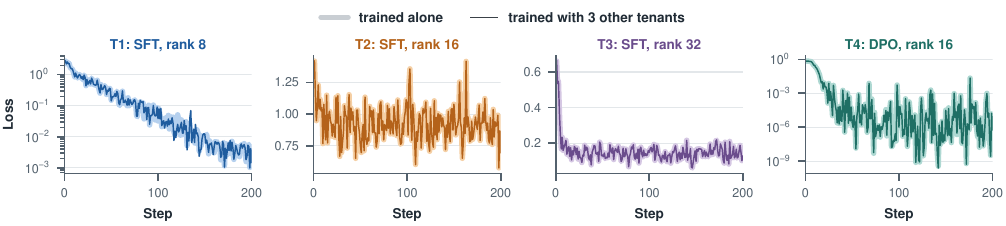}
\caption{Unsmoothed training loss of four Qwen3.5-9B tenants with different tasks, ranks, and learning rates, each trained alone (thick, light) and sharing the base (thin, dark).}
\label{fig:a1-isolation}
\vskip 0.1in
\includegraphics[width=\textwidth]{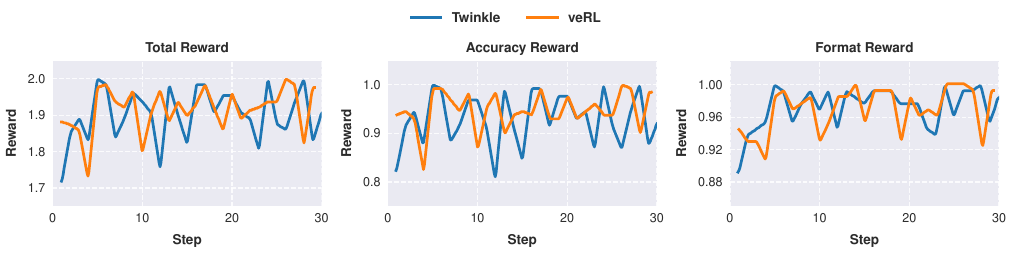}
\caption{GRPO rewards of Twinkle and veRL for Qwen3-4B on GSM8K on eight NVIDIA GPUs (128 completions per global batch).}
\label{fig:rl-rewards}
\end{figure*}

\begin{table*}[t]
\centering
\caption{Shared and dedicated deployments on Ascend NPUs.}
\label{tab:multitenant_resources}
\vskip 0.1in
\scriptsize
\setlength{\tabcolsep}{3.2pt}
\renewcommand{\arraystretch}{1.05}
\begin{tabular*}{\textwidth}{@{\extracolsep{\fill}}l c l r r r r r@{}}
\toprule
Workload & \makecell[c]{Tenants\\($N$)} & Devices & \makecell[c]{Memory per device (GiB)\\Dedicated / Shared} & \makecell[c]{Memory\\saving} & \makecell[c]{Update time (s)\\Dedicated / Shared} & \makecell[c]{Update\\overhead} & Interval (s) \\
\midrule
Qwen3.5-4B & 2 & 1 NPU & 11.74 / 11.79 & 49.8\% & 0.61 / 0.67 & 9.8\% & 1.33 \\
Qwen3.5-4B & 4 & 1 NPU & 11.74 / 12.91 & 72.5\% & 0.61 / 0.65 & 6.6\% & 2.60 \\
Qwen3.5-9B & 5 & 1 NPU & 28.49 / 34.37 & 75.9\% & 3.26 / 4.17 & 27.9\% & 20.74 \\
DeepSeek-V4-Flash-0731 & 3 & 32 NPUs & 54.09 / 55.40 & 65.9\% & 8.70 / 9.13 & 4.9\% & 26.82 \\
\bottomrule
\end{tabular*}
\end{table*}

\subsection{Multi-Tenant Correctness}
\label{sec:eval-isolation}
Sharing a base is safe only if each tenant trains as it would alone. We train four tenants with different tasks, ranks, and learning rates on one Qwen3.5-9B base \cite{qwen35_9b2026,qwen2026qwen35}: supervised fine-tuning on self-cognition (rank 8), Alpaca-GPT4 (rank 16), and MetaMathQA (rank 32), and DPO on preference pairs (rank 16). The model is sharded with FSDP2 over four Ascend NPUs and served over HTTP; each tenant runs 200 steps with batch size 8. Training on Ascend is not bitwise reproducible, so we train each tenant alone twice and take the difference between the two solo runs as the noise floor.

Figure~\ref{fig:a1-isolation} overlays each tenant's loss when trained alone and when sharing the base. For all four tenants the curves coincide, although the tenants differ in task, rank, and loss scale. Across tenants, the mean per-step loss difference between the shared and solo runs is $2.5\times10^{-4}$ to $4.2\times10^{-3}$, and between the two solo runs it is $4.4\times10^{-4}$ to $5.5\times10^{-3}$. Sharing thus moves a tenant's loss no further than simply rerunning the same solo job. For the first 6 to 49 steps, depending on the tenant, all three runs are bitwise identical, and they first differ at the same step. The differences therefore come from nondeterministic accumulation order on Ascend, not from sharing: a leaked gradient or optimizer state would separate the shared run from the second step.

\subsection{GRPO Training Effectiveness}
\label{sec:eval-grpo-rewards}
Driving GRPO from the client should not change what the model learns (Section~\ref{sec:composing-a-training-loop}). We check this against veRL \cite{sheng2024hybridflow}, a dedicated RL framework. Both systems train Qwen3-4B \cite{qwen2025qwen3} on GSM8K \cite{cobbe2021gsm8k} with accuracy and format rewards on eight NVIDIA B200 GPUs (four for training, four for inference), generating 128 completions per global batch across eight mini-batches.

Figure~\ref{fig:rl-rewards} shows the total, accuracy, and format rewards over 30 steps. On all three metrics the Twinkle and veRL curves fluctuate within the same range. Moving rollout generation, reward scoring, and policy updates into client operations therefore leaves the learning dynamics on par with an integrated RL engine.

\subsection{Resource Sharing}
\label{sec:multi-tenant-training-efficiency-and-scalability}
\label{sec:eval-resource-sharing}
Each row of Table~\ref{tab:multitenant_resources} runs $N$ tenants in two ways on Ascend NPUs. In the shared setting, all $N$ tenants train on one deployment, which uses the devices in the Devices column. In the dedicated setting, each tenant has its own deployment on the same number of devices. Memory saving is how much less memory the shared deployment uses than the $N$ dedicated deployments together. Update time is the average time per update; in the shared setting, it is the total time divided by the number of updates from all tenants. Update overhead is how much longer this time is than in the dedicated setting. Interval is how long one tenant waits between its own updates in the shared setting.

Savings grow with tenant count, from 49.8\% with two Qwen3.5-4B tenants to 75.9\% with five Qwen3.5-9B tenants, while update overhead stays between 4.9\% and 27.9\%. The per-tenant interval grows roughly in proportion to the number of tenants, since operations on a replica are serialized (Section~\ref{sec:service-scheduling}).

\subsection{Training Performance}
\label{sec:end-to-end-reinforcement-learning}
\label{sec:eval-performance}
Moving the training loop to the client adds service calls between stages, so we check that it does not slow GRPO down. Table~\ref{tab:grpo_latency} compares the average time per global-batch step against veRL, from rollout generation through reward scoring and advantage estimation to the parameter update. The GPU run uses the setup of Section~\ref{sec:eval-grpo-rewards}, and a step covers all eight mini-batches. The NPU run uses four Ascend NPUs (two for training, two for inference) with 32 completions per global batch, and both systems train with FSDP2. Twinkle takes 12.5\% and 33.3\% less time per step than veRL on GPU and NPU, so the client-driven loop is no slower than an integrated RL engine.

\begin{table}[t]
\centering
\caption{Mean global-batch step time: Qwen3-4B GRPO, GSM8K.}
\label{tab:grpo_latency}
\vskip 0.1in
\scriptsize
\setlength{\tabcolsep}{3.2pt}
\renewcommand{\arraystretch}{1.05}
\begin{tabularx}{\columnwidth}{@{}l >{\centering\arraybackslash}X r r r@{}}
\toprule
Platform & Completions per Global Batch & veRL (s/step) & Twinkle (s/step) & Time Reduction \\
\midrule
NVIDIA GPU & 128 & 80 & 70 & 12.5\% \\
Ascend NPU & 32 & 30 & 20 & 33.3\% \\
\bottomrule
\end{tabularx}
\end{table}

\begin{table*}[t]
\centering
\caption{Models, backends, and hardware running the same client workflow, with LoRA throughput on \texttt{swift/self-cognition} at global batch 8 over timed steps. 1.5B throughputs follow the mesh order; --: not measured.}
\label{tab:coverage}
\label{tab:throughput}
\vskip 0.1in
\scriptsize
\setlength{\tabcolsep}{3.2pt}
\renewcommand{\arraystretch}{1.05}
\begin{tabularx}{\textwidth}{@{}>{\raggedright\arraybackslash}X r l l >{\raggedright\arraybackslash}X r@{}}
\toprule
Model & Parameters & Backend & Hardware & Parallelism & Throughput (iters/s) \\
\midrule
DeepSeek-R1-Distill-Qwen-1.5B & 1.5B & Transformers & 8$\times$ NVIDIA B200 & DP8 / DP4 FSDP2 / DP2 FSDP4 / FSDP8 & 1.35 / 0.40 / 0.45 / 0.44 \\
Qwen3-4B & 4B & Megatron & 8$\times$ NVIDIA B200 & TP2 PP2 CP2 DP1 & 0.46 \\
Qwen3.5-9B & 9.46B & Transformers & 4$\times$ Ascend NPU & FSDP-4 & -- \\
Qwen3-30B-A3B & 30B (3B active) & Transformers & 8$\times$ NVIDIA B200 & FSDP-8 & -- \\
Qwen3-30B-A3B & 30B (3B active) & Megatron & 8$\times$ NVIDIA B200 & TP2 PP2 EP2 SP DP2 & 0.29 \\
DeepSeek-V4-Flash-0731 & 284B (MoE) & Transformers & 32$\times$ Ascend NPU & FSDP-32 EP-32 & 0.11 \\
\bottomrule
\end{tabularx}
\end{table*}

\subsection{Remote Call Overhead}
\label{sec:client-server-overhead}
\label{sec:eval-remote-overhead}
Every operation crosses an HTTP boundary, so we measure what that costs. We run identical client code for Qwen3.5-4B training on one B200 GPU, once in-process and once through the remote client. Steady-state step time is about 1.0\,s in both, because \texttt{forward\_backward}, \texttt{optim\_step}, and \texttt{sample} run server-side and only small control messages cross the boundary. The overhead is a one-time cold start of 78\,s remotely against 7\,s in-process.

\subsection{Coverage}
\label{sec:model-scale-and-backend-coverage}
\label{sec:eval-coverage}
\label{sec:throughput-and-parallelism}
One client workflow should run unchanged across model sizes, backends, and hardware. Table~\ref{tab:coverage} lists the configurations on which the same \texttt{TwinkleModel} operations completed, from a 1.5B dense model to the 284B DeepSeek-V4-Flash-0731 \cite{deepseek2026v4} mixture-of-experts model, on both the Transformers and Megatron backends, and on NVIDIA B200 GPUs and Ascend NPUs.

\subsection{Production Deployment}
\label{sec:eval-deployment}
Twinkle is the core training infrastructure for the major models at China Merchants Bank, and it backs a training service for models from Qwen3.5-9B to DeepSeek-V4-Flash-0731. The system has been running reliably within the bank since April 2026, supporting more than 1,000 training jobs per month on average. Users reach it in two ways. In the low-code path, a user picks the model, data, and hyperparameters in a web UI and launches a job; in the high-code path, a user obtains an API key and writes a client program against the service (Section~\ref{sec:program-interface}). Both paths issue the same operations. In production, up to five tenants share one resident base model. The DeepSeek-V4-Flash-0731 training service is deployed on 32 NPUs instead of 96, with 65.9\% less aggregate memory than dedicated per-job deployments (Table~\ref{tab:multitenant_resources}). LoRA training of Qwen3.6-27B is priced at about 20~CNY (about US\$2.8) per million tokens; Tinker lists US\$4.10 per million training tokens for the same model~\cite{tinker2025}.

Moving the training loop to the client turns a run into a long sequence of remote calls, so connections between client and server do drop in production. Each operation runs on the server as a task recorded under a request ID; when a connection drops, the client retries retrieving that task with exponential backoff, so the operation is neither lost nor executed twice. If the client stays away past the heartbeat timeout, the server reclaims its slot (Section~\ref{sec:checkpoints-and-reclamation}). Restarting the program loads the last saved adapter and optimizer state into a free slot, and training continues from there.

\section{Exploration}
\label{sec:exploration}
Because operations are issued at mini-batch granularity, a workflow that matches no fixed algorithm is still a program over the same operations. This section describes two such programs: a self-evolving training loop, and an agent that writes and runs Twinkle programs.

\subsection{Self-Evolving Training}
\label{sec:self-evolving-task-generation}
In the self-evolving program, the model proposes its own tasks, as in Absolute Zero~\citep{absolutezero} and R-Zero~\citep{rzero}. In each round, the policy states a task with a check script, attempts it several times, and keeps tasks whose pass count falls in a target band; one optimizer step then trains proposals on the pass rate they induce and attempts on the check script. The round calls only the operations of Section~\ref{sec:operation-centric-training}, on the same workers, and model-written code runs in sandboxed microVMs through AgentENV~\cite{agentenv}.

On ten benchmarks evaluated with EvalScope~\cite{evalscope}, using greedy decoding and no benchmark questions in training, the Qwen3-4B checkpoint after 16 iterations improves all ten scores over the base model (Table~\ref{tab:self_evolving}); the mean rises from 72.35\% to 74.08\%.

\subsection{Twinkle Auto}
\label{sec:twinkle-auto}
Twinkle Auto is a terminal chat agent that turns a training goal into a Twinkle program. Its tools start the service, write and launch the program, pause, resume, or stop it, and read its metrics. A background monitor reads the running program's logs and metrics and, when the program fails, rewrites and relaunches it. Skills specialize the agent: Markdown documents appended to its system prompt.

\begin{table}[t]
\centering
\caption{Self-evolving training on Qwen3-4B. AMC23 and AIME25 report mean@32; HumanEval reports pass@1.}
\label{tab:self_evolving}
\vskip 0.1in
\small
\setlength{\tabcolsep}{3pt}
\begin{tabular}{lrr@{\hspace{1em}}lrr}
\toprule
Benchmark & Base & Iter-16 & Benchmark & Base & Iter-16 \\
\midrule
MATH500       & 94.40 & 96.00 & AIME25    & 65.73 & 68.54 \\
GSM8K         & 93.71 & 94.31 & SuperGPQA & 41.60 & 42.46 \\
MinervaMath   & 59.19 & 60.66 & MMLU-Pro  & 69.61 & 70.29 \\
OlympiadBench & 75.52 & 76.71 & HumanEval & 78.66 & 84.15 \\
AMC23         & 96.95 & 99.14 & MBPP      & 48.15 & 48.56 \\
\midrule
Mean          & 72.35 & 74.08 &           &       &       \\
\bottomrule
\end{tabular}
\end{table}

\section{Conclusion}
\label{sec:conclusion}
We have presented Twinkle, a Training-as-a-Service infrastructure for multi-tenant LLM post-training. Twinkle makes training operations, not training loops, the execution boundary, and separates tenant state from the deployed model. Tenants running different workflows therefore share one resident base through the same operations, which also drive hybrid and full-parameter training. Shared tenants train as they would alone with a fraction of the memory, and client-driven GRPO learns on par with veRL without running slower. Twinkle is the core training infrastructure at China Merchants Bank.

\section*{Contributors}
\label{sec:contributors}
\textbf{ModelScope Team, Alibaba Group Inc.:} Yuze Zhao, Yunlin Mao, Jinghan Hu, Yingda Chen.

\textbf{China Merchants Bank:} Peixiang Tan, Kaiwen Wei, Jialin Li, Lingchen Cai, Meiqing Zhang.

\FloatBarrier
\bibliographystyle{plainnat}
\bibliography{references}

\clearpage
\onecolumn
\appendix
\renewcommand{\thetable}{A\arabic{table}}
\renewcommand{\theHtable}{A\arabic{table}}
\setcounter{table}{0}
\section{Appendix: Architectural Comparison with Existing Systems}
\label{sec:appendix-architectural-comparison-with-existing-}
\begin{table}[H]
\centering
\caption{Architectural Comparison with Representative Systems}
\label{tab:comparison}
\vskip 0.1in
\scriptsize
\setlength{\tabcolsep}{3.2pt}
\renewcommand{\arraystretch}{1.05}
\begin{tabularx}{\textwidth}{@{}>{\raggedright\arraybackslash}X >{\raggedright\arraybackslash}X >{\raggedright\arraybackslash}X >{\raggedright\arraybackslash}X >{\raggedright\arraybackslash}X >{\raggedright\arraybackslash}X@{}}
\toprule
System & Interface Paradigm & Multi-Tenancy Mechanism & Distributed Engine & Control/Data Decoupling & Hardware Ecosystem \\
\midrule
\textbf{Tinker} \cite{tinker2025} & Operation API (\texttt{fwd\_bwd}) & Proprietary Cloud Scheduling & Opaque (FSDP-style) & Inline JSON over HTTP & NVIDIA Cloud \\
\textbf{TuFT} (AgentScope) \cite{tuft2025} & Tinker SDK Compatible & Discrete Rank Slots & FSDP2 (1-D Mesh) / Transformers & Inline JSON / Protobuf & NVIDIA GPU \\
\textbf{OpenTinker} (UIUC) \cite{opentinker2026} & Own HTTP API (Server-Side PPO Step) & Dedicated GPUs per Job & veRL \cite{sheng2024hybridflow} (FSDP / Megatron) & DataProto over HTTP & NVIDIA GPU \\
\textbf{SkyRL} (NovaSky) \cite{skyrl2025} & Tinker API Compatible & Host-Device Swap (Megatron) / Resident Slots (JAX) & Megatron / JAX / FSDP (Single Tenant) & Inline HTTP Packing & NVIDIA/AMD GPU, TPU \\
\textbf{S-LoRA / Punica} \cite{chen2023punica,sheng2023slora} & Inference Request API & SGMV / Dynamic Paging (PagedLoRA) & None (Inference Only) & N/A & NVIDIA GPU \\
\textbf{mLoRA / LobRA} \cite{ye2023mlora,lin2025lobra} & Standalone Job CLI & Fused Homogeneous SFT Batches & DDP / Single-Node & None & NVIDIA GPU \\
\textbf{Twinkle (Ours)} & \textbf{Tinker Superset + RPC} & \textbf{Pre-Allocated Slots + Rank Slicing} & \textbf{FSDP2+EP+SP / Megatron 3D} & \textbf{TransferQueue + DataRef} & \textbf{NVIDIA CUDA + Ascend HCCL} \\
\bottomrule
\end{tabularx}
\end{table}
\section{Appendix: Native and Tinker-Compatible API Mapping}
\label{sec:appendix-native-and-tinker-compatible-api-mappin}
\begin{table}[H]
\centering
\caption{Mapping between Native Twinkle Operations and Tinker-Compatible Interfaces}
\label{tab:api_mapping}
\vskip 0.1in
\scriptsize
\setlength{\tabcolsep}{3.2pt}
\renewcommand{\arraystretch}{1.05}
\begin{tabularx}{\textwidth}{@{}>{\raggedright\arraybackslash}X >{\raggedright\arraybackslash}X >{\raggedright\arraybackslash}X >{\raggedright\arraybackslash}X@{}}
\toprule
Operation Category & Native API & Tinker-Compatible API & Semantics and Differences \\
\midrule
\textbf{Model Configuration} & \texttt{add\_\allowbreak{}adapter\_\allowbreak{}to\_\allowbreak{}model()}, \texttt{set\_loss()}, \texttt{set\_optimizer()} & \texttt{create\_\allowbreak{}lora\_\allowbreak{}training\_\allowbreak{}client()} & Native explicitly configures adapter, loss objective, and optimizer settings upfront. Tinker creates the adapter context, while loss configurations accompany \texttt{forward\_\allowbreak{}backward()} and optimizer hyperparameters accompany \texttt{optim\_step()}. \\
\textbf{Evaluation} & \texttt{forward\_only()} & \texttt{forward()} & Evaluates model without gradient computation, returning extracted metrics or token log probabilities for reference and evaluation purposes. \\
\textbf{Training} & \texttt{forward\_\allowbreak{}backward()} & \texttt{forward\_\allowbreak{}backward()} & Computes and accumulates gradients into backend parameter buffers according to the configured accumulation steps. \\
\textbf{Parameter Update} & \texttt{clip\_\allowbreak{}grad\_\allowbreak{}and\_\allowbreak{}step()} & \texttt{optim\_step()} & Native applies gradient clipping and advances preconfigured optimizer and scheduler states. Tinker accepts per-step Adam hyperparameters and resets accumulated gradients. \\
\textbf{Sampling} & \texttt{sample()} / \texttt{asample()} & \texttt{sample()} & Dispatches prompt rollouts to collocated or disaggregated inference workers; native supports both synchronous and asynchronous generation calls. \\
\textbf{State Persistence} & \texttt{save()} & \texttt{save\_weights()} / \texttt{save\_state()} / \texttt{save\_\allowbreak{}weights\_\allowbreak{}for\_\allowbreak{}sampler()} & Saves model or adapter weights, with optional training state. Native \texttt{save()} excludes optimizer state unless \texttt{save\_\allowbreak{}optimizer=True}; Tinker exposes separate methods for weights-only checkpoints, training-state checkpoints, and sampler-ready weights. \\
\textbf{Data Indirection} & \texttt{DataRef} & Not exposed by the compatibility interface & Native passes opaque references to server-stored rows across RPC calls; Tinker compatibility uses standard inline payload serialization. \\
\bottomrule
\end{tabularx}
\end{table}
\section{Appendix: Component Execution Policies and Systems Semantics}
\label{sec:appendix-component-execution-policies-and-system}
\begin{table}[H]
\centering
\caption{Component Execution Policies and Systems Semantics}
\label{tab:component_policies}
\vskip 0.1in
\scriptsize
\setlength{\tabcolsep}{3.2pt}
\renewcommand{\arraystretch}{1.05}
\begin{tabularx}{\textwidth}{@{}>{\raggedright\arraybackslash}X >{\raggedright\arraybackslash}X >{\raggedright\arraybackslash}X@{}}
\toprule
Policy / Parameter & Systems Semantics & Representative Systems Use \\
\midrule
\texttt{execute='first'} & Targets the first worker in the provisioned worker list & Centralized metadata query, single-point coordination \\
\texttt{execute='peer'} & Targets a designated peer worker within the pool & Point-to-point worker interactions \\
\texttt{execute='all'} & Invokes all provisioned workers in the pool & Distributed forward, backward, parameter updates \\
\texttt{dispatch='all'} & Broadcasts identical arguments to all participating workers & Shared hyperparameters, loss configurations \\
\texttt{dispatch='slice'} & Partitions list inputs evenly across target workers & Parallel data preprocessing \\
\texttt{dispatch='slice\_\allowbreak{}dp'} & Partitions input batches by effective data-parallel coordinate & Distributed training batch distribution across mesh \\
\texttt{collect='first'} & Returns the output from the first participating worker & Replicated parameter norm, scalar metadata \\
\texttt{collect='last\_\allowbreak{}pp'} & Extracts outputs from the terminal pipeline-parallel stage & Retrieving final-stage outputs \\
\texttt{collect='mean'} / \texttt{'sum'} & Performs driver-side arithmetic aggregation over returned outputs & Scalar training metrics (loss, throughput) \\
\texttt{lazy\_\allowbreak{}collect=True} & Defers driver-side result materialization via future wrappers & Inter-component data pipelining without driver unmarshaling \\
\texttt{sync=True} & Blocks the driver caller until worker invocations complete & Enforcing invocation ordering and completion \\
\bottomrule
\end{tabularx}
\end{table}
\section{Appendix: Dual Computational Pathways for Multi-Tenant LoRA}
\label{sec:appendix-dual-computational-pathways-for-multi-t}
Depending on target module geometry, Twinkle implements two complementary evaluation paths for physical LoRA slots. For standard LoRA scaling and the illustrated weight layouts:

\begin{enumerate}
\item \emph{Ordinary Linear LoRA (\texttt{MultiLora}):} For standard linear projections (e.g., attention projections in Transformers), low-rank updates evaluate directly in activation space without constructing full dense weight matrices:
\end{enumerate}
\[ y = x W_{\text{base}} + \frac{\alpha}{r} \cdot \left( x W_{A, k}[:r, :]^T \right) W_{B, k}[:, :r]^T \]
\begin{enumerate}
\item \emph{Target-Parameter LoRA (\texttt{Target\allowbreak{}Parameter\allowbreak{}Lora\allowbreak{}Wrapper}):} For fused projections or expert-parallel MoE weights (e.g., Megatron fused QKV matrices and DeepSeek expert layers), Twinkle constructs the low-rank delta weight tensor $\Delta W_k$:
\end{enumerate}
\[ \Delta W_k = \frac{\alpha}{r} \cdot \left( W_{B, k}[:, :, :r] \ @ \ W_{A, k}[:, :r, :] \right) \]
using a parameter proxy (\texttt{Lora\allowbreak{}Parameter\allowbreak{}Proxy}) that intercepts parameter access via PyTorch parametrization, evaluating $W_{\text{base}} + \Delta W_k$ directly during forward execution.

\section{Appendix: Program Interface Catalog}
\label{sec:appendix-program-plane-interface-catalog}
This appendix lists the model operations, the RL-pipeline components, and the shipped losses.

\subsection{Primitive Operations}
\label{sec:primitive-operations}
\begin{table}[H]
\centering
\caption{Primitive and Composite \texttt{TwinkleModel} Operations}
\label{tab:twinkle_ops}
\vskip 0.1in
\scriptsize
\setlength{\tabcolsep}{3.2pt}
\renewcommand{\arraystretch}{1.05}
\begin{tabularx}{\textwidth}{@{}>{\raggedright\arraybackslash}X >{\raggedright\arraybackslash}X >{\raggedright\arraybackslash}X@{}}
\toprule
Category & Operations & Role \\
\midrule
\textbf{Configuration} & \texttt{set\_loss}, \texttt{set\_optimizer}, \texttt{set\_lr\_scheduler}, \texttt{set\_template}, \texttt{set\_processor}, \texttt{add\_\allowbreak{}adapter\_\allowbreak{}to\_\allowbreak{}model} & Bind training machinery to a logical context \\
\textbf{Computation} & \texttt{forward}, \texttt{forward\_only}, \texttt{calculate\_loss}, \texttt{backward} & Evaluate inputs or accumulate gradients \\
\textbf{Update} & \texttt{clip\_grad\_norm}, \texttt{step}, \texttt{zero\_grad}, \texttt{lr\_step} & Clip gradients, apply the optimizer, reset gradients, and advance the scheduler \\
\textbf{Composition} & \texttt{forward\_backward}, \texttt{clip\_\allowbreak{}grad\_\allowbreak{}and\_\allowbreak{}step} & Convenience wrappers defined in terms of the primitives above \\
\textbf{Persistence / observation} & \texttt{save}, \texttt{load}, \texttt{get\_state\_dict}, \texttt{add\_metric}, \texttt{calculate\_metric} & Checkpoints, state dicts, and metric accumulation \\
\bottomrule
\end{tabularx}
\end{table}
Every operation accepts an optional \texttt{adapter\_name}, so a single model instance can direct a call at a specific adapter. Transformers implements the decoupled computation primitives; Megatron retains scheduled execution behind \texttt{forward\_backward} and \texttt{forward\_only} (Section~\ref{sec:operations-to-backends}). A supervised loop is a short program over these operations:

\begin{lstlisting}[language=Python]
model = TransformersModel(model_id=base_model, remote_group='default')
model.add_adapter_to_model('default', lora_config, gradient_accumulation_steps=2)
model.set_optimizer(optimizer_cls='AdamW', lr=1e-4)
model.set_lr_scheduler(scheduler_cls='CosineWarmupScheduler',
                       num_warmup_steps=5, num_training_steps=len(dataloader))

for step, batch in enumerate(dataloader):
    model.forward_backward(inputs=batch)
    model.clip_grad_and_step()
    if step % 20 == 0:
        print(model.calculate_metric(is_training=True))
model.save('last-checkpoint')
\end{lstlisting}
\subsection{Components and RL-Pipeline Implementations}
\label{sec:components-and-rl-pipeline-implementations}
Table~\ref{tab:rl_components} records the implementation choices for sampling, scoring, advantage estimation, and weight synchronization.

\begin{table}[H]
\centering
\caption{Sampler, Reward, Advantage, and CheckpointEngine Implementations}
\label{tab:rl_components}
\vskip 0.1in
\scriptsize
\setlength{\tabcolsep}{3.2pt}
\renewcommand{\arraystretch}{1.05}
\begin{tabularx}{\textwidth}{@{}>{\raggedright\arraybackslash}X >{\raggedright\arraybackslash}X >{\raggedright\arraybackslash}X@{}}
\toprule
Component & Implementation choices & Notes \\
\midrule
\texttt{Sampler} & vLLM; SGLang; Transformers & High-throughput rollout with continuous batching (vLLM, SGLang), versus evaluation and offline sampling on the training weights (Transformers) \\
\texttt{Reward} & Math answer checking, format compliance, benchmark-specific graders & Same \texttt{InputFeature} / \texttt{Trajectory} contract as other pipeline stages; user-defined rewards use the same interface \\
\texttt{Advantage} & Group-relative, GAE, or leave-one-out; normalization per group, across the batch, or none & Estimator and normalization are selected independently \\
\texttt{CheckpointEngine} & NCCL or HCCL, bucketed transfer; full merged weights or LoRA deltas & Distinct from durable \texttt{save} (Section~\ref{sec:operation-interface}). In multi-tenant deployments, tenant LoRA adapters can be attached directly to vLLM, so a per-tenant merge is not required \\
\bottomrule
\end{tabularx}
\end{table}
\subsection{Loss Contract and Shipped Objectives}
\label{sec:loss-contract-and-shipped-objectives}
A \texttt{Loss} is a callable over \texttt{InputFeature} and \texttt{ModelOutput}. It may be a function, a class implementing \texttt{\_\_call\_\_}, or a hub identifier such as \texttt{model.set\_\allowbreak{}loss('ms://my\_\allowbreak{}group/my\_\allowbreak{}loss')}:

\begin{lstlisting}[language=Python]
def my_loss(inputs: InputFeature, outputs: ModelOutput, **kwargs):
    ...
    return loss

model.set_loss(my_loss)
\end{lstlisting}
\begin{table}[H]
\centering
\caption{Shipped Loss Functions}
\label{tab:loss_catalog}
\vskip 0.1in
\scriptsize
\setlength{\tabcolsep}{3.2pt}
\renewcommand{\arraystretch}{1.05}
\begin{tabularx}{\textwidth}{@{}>{\raggedright\arraybackslash}X >{\raggedright\arraybackslash}X@{}}
\toprule
Loss & Typical use \\
\midrule
Cross-entropy and a memory-efficient chunked variant & Supervised fine-tuning \\
DPO & Preference optimization \\
GKD & Distillation \\
GRPO & Reinforcement learning \\
Value loss & Critic-based PPO \\
On-policy self-distillation (OPSD) & On-policy distillation \\
InfoNCE \cite{infonce} & Contrastive embedding training, with in-batch negatives gathered across data-parallel ranks \\
Mean-squared error & Regression \\
\bottomrule
\end{tabularx}
\end{table}
These objectives share the same \texttt{InputFeature} / \texttt{ModelOutput} contract. Changing a recipe consists of binding a different loss and reordering operations rather than introducing a trainer subclass.

\section{Appendix: Kernel Operator Catalog}
\label{sec:appendix-kernel-operator-catalog}
\begin{table}[H]
\centering
\caption{Registered Kernel Operators}
\label{tab:kernel_ops}
\vskip 0.1in
\scriptsize
\setlength{\tabcolsep}{3.2pt}
\renewcommand{\arraystretch}{1.05}
\begin{tabularx}{\textwidth}{@{}>{\raggedright\arraybackslash}X >{\raggedright\arraybackslash}X@{}}
\toprule
Operator & Substitution target \\
\midrule
Mixture-of-experts routing & Token-to-expert assignment \\
Expert parallelism & Expert-parallel dispatch \\
Linear attention & Stateful linear-attention layers \\
GeGLU / SwiGLU & Fused gated activations \\
RMS normalization & Normalization layers \\
Rotary embeddings & Position encoding \\
Scaled dot-product attention & Attention \\
\bottomrule
\end{tabularx}
\end{table}
Each operator is registered once and ships several backend implementations: \texttt{aclnn} / fused Ascend operators on NPUs and Liger kernels otherwise. Once kernel substitution is enabled, the registry (Section~\ref{sec:hardware-integration-and-kernel-specialization}) selects an implementation for the active platform; if no candidate is viable, Twinkle retains the original model implementation. The training loop neither names a kernel nor branches on hardware.

\section{Appendix: Experimental Environments}
\label{sec:appendix-experimental-environments}
Table~\ref{tab:environments} lists the hardware and software of each testbed in Section~\ref{sec:evaluation}.

\begin{table}[H]
\centering
\caption{Hardware and Software of the Evaluation Testbeds}
\label{tab:environments}
\vskip 0.1in
\scriptsize
\setlength{\tabcolsep}{3.2pt}
\renewcommand{\arraystretch}{1.05}
\begin{tabularx}{\textwidth}{@{}>{\raggedright\arraybackslash}p{0.2\textwidth} >{\raggedright\arraybackslash}p{0.24\textwidth} >{\raggedright\arraybackslash}X@{}}
\toprule
Experiments & Hardware & Software \\
\midrule
Multi-tenant correctness (Section~\ref{sec:eval-isolation}) & 4$\times$ Huawei Ascend NPU (64\,GB) in one node & Twinkle 0.4.0.dev0, PyTorch 2.10.0 with torch\_npu 2.10.0.post7, CANN 9.2.0, Transformers 5.14.1, PEFT 0.21.2, Ray 2.59.0, Python 3.12 \\
Coverage on B200 and remote overhead (Sections~\ref{sec:eval-coverage} and~\ref{sec:eval-remote-overhead}) & 8$\times$ NVIDIA B200 ($\sim$179\,GB) in one node, intra-node NCCL peer-to-peer & Twinkle 0.4.0.dev0, PyTorch 2.13.0 with CUDA 13.0, Transformers 5.17.0, Megatron-Core, vLLM 0.27.1, Ray 2.58.0, Python 3.12 \\
\bottomrule
\end{tabularx}
\end{table}
\end{document}